\documentclass[journal]{IEEEtran}
\ifCLASSINFOpdf
\else
\fi
\usepackage{amsfonts}

\usepackage{amsmath}
\usepackage{booktabs}

\usepackage{graphicx}
\usepackage{algcompatible}
\usepackage{algorithm, algcompatible}
\usepackage{algpseudocode}
\usepackage{graphicx}
\usepackage{subcaption}
\usepackage{hyperref}

\algnewcommand\algorithmicinput{\textbf{Input:}}
\algnewcommand\OUTPUT{\item[\algorithmicoutput]}
\algnewcommand\algorithmicoutput{\textbf{Output:}}
\algnewcommand\INPUT{\item[\algorithmicinput]}
\algrenewcommand{\algorithmiccomment}[1]{\hskip3em$\triangleleft$ #1}
\usepackage{siunitx}

\begin{document}
%
\title{GASS: Graph-Aware Sensor Scheduling for Heterogeneous Sensor Networks}
%
%
%

\author{Pau Ferrer-Cid, Keivan Faghih Niresi, Olga Fink
\thanks{P. Ferrer-Cid is with Universitat Politècnica de Catalunya (UPC), Spain}
\thanks{K. Faghih Niresi and O. Fink are with the Intelligent Maintenance and Operations Systems (IMOS) Laboratory, EPFL, Lausanne, Switzerland}
\thanks{Manuscript received XXX; revised XXX.}}

%
%

\markboth{Journal of \LaTeX\ XXX}%
{Ferrer-Cid \MakeLowercase{\textit{et al.}}: Graph-Aware Sensor Scheduling for Heterogeneous Sensor Networks}



\maketitle

\begin{abstract}
In energy-constrained sensor networks, the quality of monitoring depends on which sensors are activated as well as how many. When monitoring relies on reconstructing unobserved measurements, the value of sampling a sensor depends on its relationships with other sensors. Existing scheduling methods typically overlook the graph that represents these relationships in downstream tasks.
We propose graph-aware sensor scheduling (GASS). The framework learns a graph from historical measurements using a smoothness criterion, clusters sensors based on features of their measurement histories, and scores energy-constrained sensors using a weighted combination of graph centrality measures. For each cluster, an integer linear program maximizes the total score of the scheduled sensors over the day while respecting individual energy budgets. At each sampling time, GASS activates one energy-constrained sensor per cluster and keeps all unconstrained sensors active. The objective can also account for differences in sensor precision and priorities that vary over the day. A variant designed for offline reconstruction encourages broader coverage across sensors and penalizes consecutive activations of the same sensor.
We reconstruct unobserved measurements online at each sampling time using graph Tikhonov regularization and offline over a full day using Sobolev graph matrix completion. Experiments on ozone and temperature monitoring networks show that GASS supports accurate reconstruction in both settings, particularly when only a small fraction of sensors are sampled at each time.
\end{abstract}


\IEEEpeerreviewmaketitle

\section{Introduction}
\IEEEPARstart{I}{n} energy-constrained sensor networks, the quality of monitoring depends on which sensors are activated as well as how many. In applications such as industrial asset monitoring and environmental sensing, measurements from the active sensors can be used to estimate conditions at locations where measurements are unavailable \cite{ferrer2024data,karnik2024constrained, wang2024optimal, rojas2025iot}. When reconstruction uses a graph to represent relationships between sensors, those relationships can help identify which measurements are informative about unobserved nodes. 

Sensor selection can be described as the optimal selection of $q$ sensors among the $n$ sensors available in the network. This is a combinatorial problem, which is an NP-hard discrete problem, and is infeasible for medium-sized or large networks \cite{joshi2008sensor}. Convex relaxations provide a tractable approach under criteria such as A-optimality and D-optimality \cite{joshi2008sensor,rusu2017sensor}. Other methods have emerged to improve this selection, such as methods based on QR decomposition, reinforcement learning, or graph signal processing (GSP) \cite{manohar2018data, cheng2023optimal, zhang2022sparsity}. In an energy-constrained network, the decision also has a temporal dimension. Each activation uses part of a sensor’s energy budget, and its timing determines which measurements are available for reconstruction. Sensor scheduling therefore determines a sequence of active subsets over a planning horizon.

This problem is particularly relevant in heterogeneous networks, where sensors can differ in precision and in the energy available for sampling, for example when some nodes rely on solar energy harvesting \cite{sanislav2021energy}. This is where sensor scheduling comes into play. The aim is to establish a sensor activation strategy that ensures accurate signal reconstruction of the unobserved measurements, while also minimizing energy consumption and staying within the available budget. This maximizes the time between network maintenance \cite{rusu2017sensor, zhang2024joint, bushnaq2020sensor}. To address this problem, sensor selection techniques have been extended to account for the necessary energy constraints \cite{rusu2017sensor,bushnaq2020sensor}. Nevertheless, the development of sensor scheduling strategies for heterogeneous environments remains limited. The effectiveness of the resulting sensor scheduling strategy depends on how representative the active sensors are of the entire network at each sampling instant, and it directly affects the accuracy of the resulting signal reconstruction. Moreover, a growing number of downstream applications model inter-sensor relationships via a graph topology and use GSP or graph neural network (GNN) techniques \cite{ferrer2025review, niresi2026time, dong2023graph}. Nevertheless, current sensor scheduling techniques do not consider the role of sensors in the underlying graph topology or their contribution to graph-based downstream tasks.


To address this gap, we propose the graph-aware sensor scheduling framework (GASS). Unlike existing energy-aware schedulers, GASS takes into account the graph topology representing the sensor relationships. First, it learns a graph from the data using a signal smoothness criterion, clusters the sensors based on features from historical measurements, and uses a topology-aware selection criterion based on graph centrality measures \cite{niresi2026time}. Then, the scheduling is formulated on a cluster basis using an integer linear program to enforce per-sensor energy constraints and promote the selection of sensors with high topological scores for graph signal reconstruction tasks. This formulation also accounts for unconstrained sensors, sensors with varying degrees of precision, and time-dependent priorities by including additional terms in the objective function. Furthermore, a variant of GASS that promotes broader activation coverage among sensors has been developed for offline signal reconstruction tasks. The experiments using two real sensor network deployments demonstrate accurate signal reconstruction using GASS, particularly at low sampling rates. More specifically:
\begin{itemize}
    \item we propose an efficient graph-aware sensor scheduling framework for heterogeneous energy-constrained sensor networks,
    \item we couple the proposed scheduling framework with two graph signal reconstruction modes: graph Tikhonov regularization for real-time estimates and Sobolev smoothness-based matrix completion for offline estimates,
    \item we evaluate the proposed framework against other baseline models on two real datasets: an air quality sensor network and a temperature sensor network,
\end{itemize}
The manuscript is structured as follows: Section \ref{sec:rw} presents the related work. Section \ref{sec:methods} describes the proposed sensor scheduling framework. Section \ref{sec:data} introduces the two case studies used to evaluate the proposed model, and Section \ref{sec:results} presents the evaluation experiments and results. Finally, Section \ref{sec:conclusion} concludes the paper.

\section{Related Work}
\label{sec:rw}
\textbf{Sensor selection in monitoring networks} plays an important role in designing IoT node deployments for numerous downstream applications, such as field reconstruction or anomaly detection, among others. Joshi and Boyd \cite{joshi2008sensor} proposed a convex relaxation approach to the discrete combinatorial selection problem by leveraging different design-of-experiments optimality criteria based on the Fisher information matrix (FIM) or error variance-covariance matrix, e.g., A-optimality or D-optimality. For instance, Rojas \textit{et al.} \cite{rojas2025iot} applied the D-optimality criterion for sensor selection for industrial digital twins. Manohar \textit{et al.} \cite{manohar2018data} proposed a greedy approximation of the D-optimality criterion for high-dimensional fields based on the pivots of the QR decomposition. This approach has been used in applications like nuclear digital twins \cite{karnik2024constrained} and industrial temperature fields \cite{chen2026optimal}, among others. These methods rely on low-rank decompositions, assuming that the signal resides in a lower-dimensional space, e.g., using singular value decomposition (SVD) basis or a dynamic mode decomposition (DMD) basis \cite{kelp2022new}. Moreover, a number of more general approaches have emerged, featuring customized cost functions for specific applications, utilizing reinforcement learning and particle swarm optimization techniques \cite{sankarasubramanian2025enhancing, kong2022}. With the adoption of GSP and graph neural network techniques for applications in monitoring networks, graph-aware sensor selection models have attracted attention. Niresi \textit{et al.} \cite{niresi2026time} proposed the time-vertex machine learning (TVML) for structural health monitoring applications, where the selection is done cluster-wise based on a topological score derived from centrality measures. Cheng \textit{et al.} \cite{cheng2023optimal} proposed a GSP-based sensor selection scheme for water distribution networks. The method relied on the graph localization operator. Furthermore, models have also been proposed to take into account the precision of the sensors, in what are known as heterogeneous or multi-class networks. Examples include convex relaxations \cite{paredes2024convex}, penalized QR pivoting techniques \cite{clark2018greedy, clark2020multi}, and other greedy approaches \cite{majumder2025greedy}. Nevertheless, these models for heterogeneous networks do not account for graph-based downstream applications. Conversely, although graph-aware techniques have been proposed for static sensor selection, to the best of our knowledge, they do not take into account energy constraints and heterogeneous sensors.

\textbf{Sensor scheduling}: He \textit{et al.} \cite{he2022collaborative} described the need for static and dynamic scheduling in monitoring networks, also known as collaborative sensing. Sensor scheduling is seen as key to promoting quality sensing while meeting energy requirements. We focus on signal reconstruction as a downstream task, but others are possible, e.g., anomaly detection. Rusu \textit{et al.} \cite{rusu2017sensor} leveraged an $l_1$-norm iterative convex relaxation reweighting approach based on optimality criteria by introducing energy consumption and communication constraints in the selection phase. Similarly, Bushnaq \textit{et al.} \cite{bushnaq2020sensor} relied on an optimality-based optimization problem followed by a random rounding scheme. Zhang \textit{et al.} \cite{zhang2022sparsity} combined spatial QR and temporal QR for static sensor scheduling based on energy profiles and employed reinforcement learning for dealing with energy harvesting scenarios. Abdulzahra \textit{et al.} \cite{abdulzahra2023optimizing} employed fuzzy C-means clustering and cluster head election for sensor selection and proposed a sensor sleeping scheme based on coverage or redundancy. Dynamic scheduling approaches have also been proposed for dealing with highly dynamic environments, e.g., energy-harvesting IoT nodes or faulty sensor networks. In this line, reinforcement learning techniques have been proposed to dynamically adjust the activation scheme based on the sensor status. Zhang \textit{et al.} \cite{zhang2024joint} proposed a power allocation scheme for maximizing the network lifetime based on an agent-based reinforcement learning system. Reinforcement learning techniques have also been proposed for scheduling in industrial sensor networks \cite{chen2022} and cognitive IoT sensors \cite{khan2025adaptive}. While sensor scheduling has been widely studied under energy and communication constraints using optimality-based criteria, these approaches do not exploit the graph structure used to model sensor relationships in downstream tasks. To the best of our knowledge, no existing scheduler jointly exploits the graph topology, enforces per-sensor energy budgets, and accounts for sensor heterogeneity.




\section{Graph-Aware Sensor Scheduling: GASS}
\label{sec:methods}
\begin{figure*}[htp]
\centering
    \includegraphics[width=\textwidth]{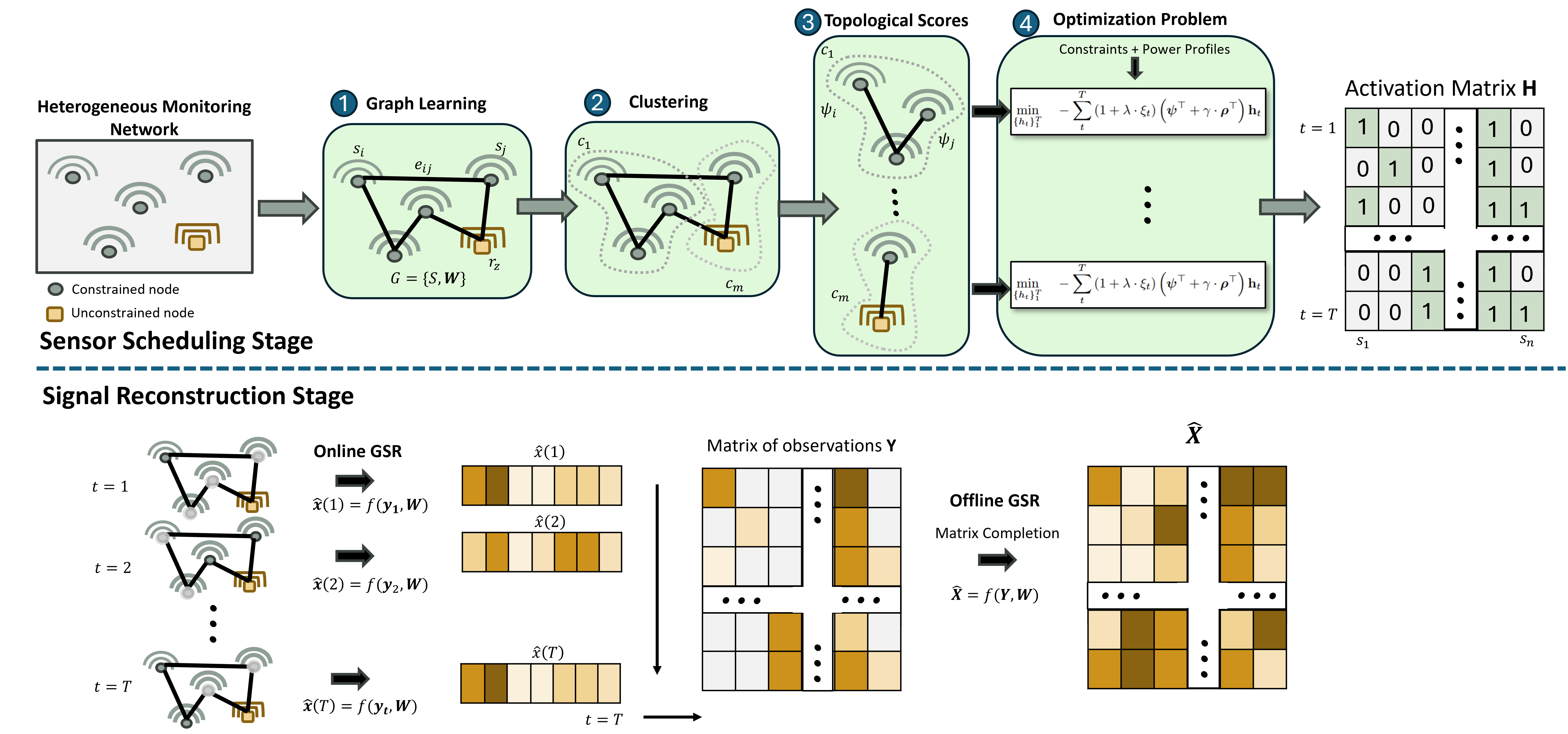}
    \caption{GASS pipeline. The first stage corresponds to the sensor scheduling phase, while the second phase corresponds to the field reconstruction using graph signal reconstruction techniques.}
    \label{fig:pipeline}
\end{figure*}

GASS uses a graph learned from historical sensor measurements to schedule sensor activations and reconstruct unobserved measurements (Fig. \ref{fig:pipeline}). It groups sensors by features of their measurement histories and scores each energy-constrained sensor using a weighted combination of graph centrality measures. Selecting one sensor per cluster ensures that each group of sensors with similar measurement behaviour is represented at every sampling time. The centrality score then favours sensors that are more prominent in the learned network. An integer linear program for each cluster allocates activations over the day while respecting individual energy budgets. Unconstrained sensors remain active throughout the day.

During deployment, GASS uses the same graph for online and offline reconstruction. Online reconstruction estimates the missing measurements at each sampling time using graph Tikhonov regularization, which exploits relationships between sensors in the current snapshot. Offline reconstruction uses Sobolev smoothness-based matrix completion to exploit both graph structure and temporal information across the day. The offline scheduling variant therefore encourages sampling a wider range of sensors and penalizes consecutive activations of the same sensor, so that measurements are distributed across sensors and times. Table \ref{tab:notation} summarizes the notation used throughout the manuscript.

\begin{table}[h]
\caption{Notation summary.}
\label{tab:notation}
\begin{tabular}{lp{60mm}}
\toprule
\textbf{Symbol}                                                                         & \textbf{Meaning}                                                                                                   \\ \midrule
$n{\in}\mathbb{N}$ & Number of sensors\\
$m{\in}\mathbb{N}$ & Number of selected sensors\\
$q{\in}\mathbb{N}$ & Number of activated sensors, including selected sensors and fixed ones\\
$\mathbf{x}_t{\in}\mathbb{R}^n$ & Network signal at time $t$\\
$\mathbf{y}_t{\in}\mathbb{R}^q$ & Measured network signal at time $t$\\
$\mathcal{C}_k$ & Set of sensors belonging to the $k$ cluster \\
$\mathcal{R}$ & Set of unconstrained sensors \\
$\mathcal{G}$  & Graph \\
$\mathbf{W}|$$\mathbf{L}{\in}\mathbb{R}^{n\times n}$ & Weight $|$ Laplacian matrix\\
$\mathbf{C}^{(k)}_t{\in}\mathbb{B}^{m\times n}$ & Sampling matrix for time $t$ and cluster $k$ \\
$\mathbf{h}^{(k)}_t{\in}\mathbb{B}^n$ & Sensor activations at time $t$ and cluster $k$ \\
$\mathbf{H}{\in}\mathbb{B}^{T\times n}$ & Matrix of sensor activations per time step \\
$\mathbf{Y}{\in}\mathbb{R}^{T\times n}$ & Zero-filled matrix of measurements \\
$\mathbf{p}{\in}\mathbb{N}^n$ & Energy budget as number of daily activations\\
$\psi_i$ & Topological score of node $i$ \\
$\boldsymbol{\theta}{\in}\mathbb{R}^n$ & Vector indicating the sensor precision \\
$\boldsymbol{\xi}{\in}\mathbb{R}^{T}$ & Vector weighting time steps by importance \\
$\alpha |\beta$ & Graph learning hyperparameters \\
$\gamma | \lambda$ & Scheduling multi-objective hyperparameters \\
$\varrho | \phi$ & Gap-promoting and balancing hyperparameters \\

$\tau$ & Tikhonov regularization hyperparameter \\
$\nu | \epsilon | \kappa$ & Graph Sobolev smoothness hyperparameters \\
\bottomrule
\end{tabular}
\end{table}

\subsection{Problem statement: Sensor Selection \& Scheduling}
Let's assume a sensor network composed of a set $\mathcal{S}$ of $n$ sensors, $|\mathcal{S}|{=}n$. Now, let's define the measurements of these sensors as a signal defined over a graph as $x: \mathcal{S}\rightarrow\mathbb{R}$, so the set of measurements of all sensors at a time instant $t$ can be denoted as $\mathbf{x}_t{\in}\mathbb{R}^n$. The graph is defined by the triplet $\mathcal{G}=\{\mathcal{S}, \mathcal{E}, \mathbf{W}\}$ representing the set of vertices (sensors) $\mathcal{S}$, the set of edges $\mathcal{E}$, and the graph weight matrix $\mathbf{W}{\in}\mathbb{R}^{n \times n}$, where $\mathcal{E}=\{e_{ij}: W_{ij}\neq 0\}$. Moreover, let's assume that in a heterogeneous network, a subset of the sensors, $\mathcal{R}\subset\mathcal{S}$, might be high-precision sensors, e.g., government-ruled sensors, that do not present power constraints. These are referred to interchangeably as fixed or unconstrained sensors.

We define the signal sampling matrix as $\mathbf{C}{\in}\{0, 1\}^{q \times n}$ where $q{<<}n$ is the number of selected sensors, defined as $q{=}m{+}|\mathcal{R}|$, whose indices are $obs{\subseteq}\mathcal{S}$, and $\mathbf{C}{=}[\mathbf{e}_{obs_1}, \dots ,\mathbf{e}_{obs_q}]^\top$, and $\mathbf{h}{=}\operatorname{diag}(\mathbf{C}^\top\mathbf{C})$ is the activation vector. $\mathbf{e}_{obs_q}$ is the column vector with all zeros but a 1 in position $obs_q$. Then, the resulting inverse problem is \cite{manohar2018data}:
\begin{equation}
\label{eq:obs}
    \mathbf{y}_t= \mathbf{C}\mathbf{x}_t + \boldsymbol{\epsilon}
\end{equation}
where $\mathbf{y}_t{\in}\mathbb{R}^q$ is the set of measurements (including the $m$ selected sensors and the $|\mathcal{R}|$ fixed sensors) with additive independent and identically distributed Gaussian noise $\boldsymbol{\epsilon}{=}\mathcal{N}(0, \sigma^2\mathbf{I}_q)$. Finding the best sensor selection implies finding the optimal sampling matrix $\mathbf{C}$. A common approach is to use the FIM $\mathbf{M}$ of the full-state observation model in eq. (\ref{eq:obs}), $\mathbf{M}{=}\frac{1}{\sigma^2}\mathbf{C^\top}\mathbf{C}$. This is singular when fewer than $n$ sensors are selected, since $\operatorname{rank}(\mathbf{C^\top}\mathbf{C}){=}q$. Then, different optimality criteria can be defined, e.g., A-optimality or D-optimality \cite{joshi2008sensor}. Usually, to avoid high-dimensional and ill-conditioned problems, it is assumed that $\mathbf{x}$ admits a low-rank representation on a given basis, e.g., using the singular value decomposition (SVD), $\mathbf{x}\approx \mathbf{U}_k\mathbf{a}$, where $\mathbf{U}_k{\in}\mathbb{R}^{n\times k}$ is the matrix containing the $k$ most significant left singular vectors and $\mathbf{a}{\in}\mathbb{R}^{k}$ is a low-dimensional representation. The corresponding FIM would be $\mathbf{M}{=}\frac{1}{\sigma^2}\mathbf{U}_k^\top\mathbf{C^\top}\mathbf{C}\mathbf{U}_k$, which is non-singular when matrix $\mathbf{C}\mathbf{U}_k$ is full column rank ($\operatorname{rank}(\mathbf{C}\mathbf{U}_k){=}k$), being $q{\geq}k$ necessary but not sufficient. This problem has been solved using convex optimization by leveraging convex relaxation techniques, assuming $\mathbf{C}$ (or alternatively $\mathbf{h}$) is defined as a real-valued matrix. Other graph-based and QR sensor selection criteria have been used \cite{niresi2026time, manohar2021optimal, wang2024optimal}.

The sensor selection problem can be adapted to the sensor scheduling scenario, where the different sensors have energy budgets $\mathbf{p}{\in}\mathbb{N}^n$, and the goal is to estimate the optimal sampling matrices $\{\mathbf{C}_t\}_{t=1}^{T}$ for every sampling time of a day while fulfilling the energy constraints:
\begin{align}
    \min_{\{\mathbf{C}_t\}_{t=1}^{T}} & \hspace{10pt} \sum_{t=1}^T\text{SelectionCriteria}\left (\mathbf{C}_t,\mathbf{x}_t \right ) \\
    s.t. &  \hspace{10pt} \mathbf{p} \;\text{Power-Budget},  \nonumber \\
    & \hspace{10pt} q \;\text{Sensors} \nonumber
\end{align}

In this paper, we approach the sensor scheduling problem for heterogeneous sensor networks from a graph perspective, where sensors of different precision and characteristics co-exist. For instance, we take into account that a subset of the sensors, $\mathcal{R}{\subset}\mathcal{S}$, might be high-precision sensors, e.g., government-ruled sensors, that do not present power constraints. Moreover, sensors of different precision can also co-exist in a heterogeneous network, therefore, the proposed model could take into account their precision $\boldsymbol{\theta}{\in}\mathbb{R}^n$. Finally, there exist other application-dependent requirements that promote better signal reconstruction at different moments of the day, e.g., better air pollution estimates during daylight hours. 

\subsection{Proposed model}
In order to formulate the sensor scheduling as an optimization problem, a selection criterion is needed. Recently, Niresi \textit{et al.} \cite{niresi2026time} introduced a sensor selection model suitable for applying graph-based downstream tasks, e.g., using a graph neural network (GNN) for anomaly detection. The proposed method performs a cluster-wise sensor selection based on a topological score $\psi_i{\in}\mathbb{R}$ defined as a weighted average of five centrality measures: degree, betweenness, eigenvector, harmonic, and localization. Hence, this is a suitable selection criterion for the sensor scheduling model for graph-based downstream tasks.

\subsubsection{Sensor selection criterion}
The sensor selection scheme defined by Niresi \textit{et al.} \cite{niresi2026time}, starts by performing feature engineering on the different sensor measurements to perform clustering, selecting $m$ clusters, and then selecting a representative sensor per cluster. A graph topology is learned from a set of historical sensor network data $\mathbf{X}^{tr}{\in}\mathbb{R}^{t_r\times n}$ using a smoothness-based graph learning algorithm \cite{kalofolias2016learn}:
\begin{align}
    \min_{\mathbf{W}} & \; \|\mathbf{W}\odot\mathbf{Z}\|_{1,1} - \alpha \mathbf{1}^{\top}log(\mathbf{W}\mathbf{1}) + \frac{\beta}{2}\|\mathbf{W}\|_F^2 \\
    s.t. &\; \mathbf{W}{\in}\mathcal{W} \nonumber
\end{align}
where $\mathbf{W}{\in}\mathbb{R}^{n\times n}$ is the graph weight matrix, $\mathcal{W}$ is the set of valid weight matrices for undirected graphs, $\mathbf{Z}{\in}\mathbb{R}^{n\times n}$ is the matrix of pairwise distances, and $\alpha$ and $\beta$ are some hyperparameters. 

Once the graph topology is learned and the clustering is performed, a representative sensor is selected for each one of the clusters as \cite{niresi2026time}:
\begin{align}
    i^* = \arg \max_{i{\in}\mathcal{C}_k}(\psi_i) 
\end{align}
where $\mathcal{C}_k{\subseteq}\mathcal{S}$ is the set of sensors in cluster $k$. Hence, the sensor with the maximal topological score is selected. This criterion allows for an extension to the sensor scheduling problem while keeping the problem linear. To take the fixed sensors $\mathcal{R}$ into account when selecting sensors based on the topological score $\psi$, we obtain the subgraph $\mathcal{G}_{\mathcal{R}^c}$ containing only the non-fixed nodes ($i\in\mathcal{R}^c$) and calculate the topological scores from this subgraph:
\begin{equation}
    \mathbf{W}^* = \mathbf{C}_{\mathcal{R}^c}\mathbf{W}\mathbf{C}_{\mathcal{R}^c}^\top
\end{equation}
where $\mathbf{C}_{\mathcal{R}^c}{\in}\{0,1\}^{|\mathcal{R}^c|\times n}$ is the selector matrix for the non-fixed sensors, and $\mathbf{W}^*{\in}\mathbb{R}^{|\mathcal{R}^c|\times |\mathcal{R}^c|}$ is the subgraph weight matrix. The corresponding toposcore of the fixed sensors is set to zero, $\boldsymbol{\psi}_{\mathcal{R}}=\mathbf{0}$.

\subsubsection{GASS sensor scheduling}
The topological scores $\psi_i$ correspond to the goodness of selection for each one of the sensors. Therefore, the following step is to perform the sensor scheduling on a cluster basis. This problem can be cast as an integer linear program (ILP) where sensors are selected depending on their topological score and the available power budget. Unconstrained sensors are assumed to have an unlimited power budget, i.e., $p_i=T \;\;\forall i \in \mathcal{R}$. This framing avoids the need for convex relaxation and rounding procedures. The optimization problem to be solved for cluster $k$ is: 
\begin{align}
\label{eq:scheduler}
    \min_{\{\mathbf{h}_t^{(k)}\}_1^{T}} & \hspace{10pt} -\sum_{t=1}^{T}\boldsymbol{\psi}^\top \mathbf{h}_t^{(k)} \\ 
    s.t. & \hspace{10pt} \sum_{i\in\mathcal C_k} h_{t,i}^{(k)} = |\mathcal{R}_{c_k}|+1 , \hspace{10pt} t=1,\dots,T  \nonumber \\
    & \hspace{10pt} \sum_{t=1}^{T} h_{t,i}^{(k)} \leq p_i , \hspace{10pt} \forall i\in\mathcal{C}_k \setminus \mathcal{R} \nonumber \\
    & \hspace{10pt}  h_{t,i}^{(k)} = 1 , \hspace{32pt} \forall i{\in}\mathcal{R}_{c_k}, \hspace{5pt}t=1,\dots,T \nonumber \\
    & \hspace{10pt}  h_{t,i}^{(k)} \in \{0, 1\}, \hspace{15pt} \forall i\in\mathcal{C}_k \setminus \mathcal{R}, \hspace{5pt} t=1, \dots,T \nonumber
\end{align}
where $\mathbf{h}^{(k)}_t{\in}\{0, 1\}^{|\mathcal{C}_k|}$ is the activation vector for a time instant of the day $t$ and cluster $k$, $|\mathcal{C}_k|$ is the number of sensors in cluster $k$, $\boldsymbol{\psi}{\in}\mathbb{R}^{|\mathcal{C}_k|}$ is the vector of topological scores for the sensors in the cluster, $\mathcal{R}_{c_k}{=}\mathcal{R}\cap\mathcal{C}_k$ is the set of unconstrained sensors present in cluster $k$. The matrix \(\mathbf{H}^{(k)}=[{\mathbf{h}^{(k)}_1}, \dots, {\mathbf{h}^{(k)}_T}]^\top{\in}\{0, 1\}^{T\times |\mathcal{C}_k|}\) corresponds to the matrix of sensor activations. The first constraint forces the selection of one constrained sensor in the cluster. Unconstrained nodes are not considered for selection; therefore, at least one constrained sensor is selected per cluster. The second constraint ensures that the power budgets are not exceeded. The third constraint forces the unconstrained nodes to be selected. The solution will allocate the entire budget for sensors with the highest topological scores until their power budget is depleted. The final network activation matrix $\mathbf{H}=[{\mathbf{H}^{(1)}}, \dots, {\mathbf{H}^{(k)}}] {\in} \{0, 1\}^{T \times n}$ defines the daily activation policy for the sensor network. Although in eq. (\ref{eq:scheduler}) we leverage the topological scores $\psi$ over a static graph $\mathbf{W}$, the framework is also applicable with different graphs depending on the sampling instant $\mathbf{W}_t$.

The optimization problem in eq. (\ref{eq:scheduler}) favors the selection of sensors based on their topological score, thereby ensuring an appropriate selection for signal reconstruction. However, when it comes to signal reconstruction using matrix completion, it is important to ensure that all sensors have obtained some measurements and that their activations are spread throughout the day rather than being continuous. Consequently, the following version of the optimization problem (GASSv2) incorporates two terms that encourage balanced activation and penalize continuous activation over time:
\begin{align}
\label{eq:scheduler_gap}
    \min_{\{\mathbf{h}_t^{(k)}\}_1^{T}, \mathbf{B}} & \hspace{10pt} \underset{\text{Toposcore selection}}{\underbrace{- \sum_{t=1}^{T}\boldsymbol{\psi}^\top \mathbf{h}_t^{(k)}}}  + \underset{\text{Gap-promoting term}}{\underbrace{\varrho\cdot \sum_{t=1}^{T-1}\sum_{i=1}^{|\mathcal{C}_k|} B_{t,i}}} \nonumber \\ 
    & \hspace{70pt} +\underset{\text{Activation balancing}}{\underbrace{\phi\cdot \max\left ( \mathbf{p}_{C_k} -{\mathbf{H}^{(k)}}^\top\mathbf{1}_{T} \right)}}  \\
    s.t. & \hspace{10pt} \sum_{i\in\mathcal{C}_k} h_{t,i}^{(k)} = |\mathcal{R}_{c_k}|+1 , \hspace{20pt} t=1,\dots,T \nonumber \\
    & \hspace{10pt} \sum_{t=1}^{T} h_{t,i}^{(k)} \leq p_i , \hspace{18pt} \forall i \in \mathcal{C}_k \setminus \mathcal{R} \nonumber \\
    & \hspace{10pt}  h_{t,i}^{(k)} = 1 , \hspace{40pt} \forall i{\in}\mathcal{R}_{c_k}, t=1,\dots,T \nonumber \\
    & \hspace{10pt}  h_{t,i}^{(k)} \in \{0, 1\} \hspace{26pt} \forall i{\in}\mathcal{C}_k \setminus \mathcal{R}, t=1, \dots, T\nonumber \\
    & \hspace{10pt} B_{t,i} \leq h_{t,i}^{(k)},  \hspace{7pt} B_{t,i} \leq h_{t+1,i}^{(k)}  \nonumber \\
    & \hspace{10pt} B_{t,i} \geq 0, \hspace{5pt} \hspace{10pt} B_{t,i} \geq h_{t,i}^{(k)} + h_{t+1,i}^{(k)} -1 \nonumber 
\end{align}
where $\mathbf{p}{\in}\mathbb{R}^{|\mathcal{C}_k|}$ is the power budget of sensors in cluster $k$ and $\mathbf{B}{\in}\{0, 1\}^{T-1 \times |\mathcal{C}_k|}$ is a boolean decision variable penalizing continuous activation. Consequently, there is a trade-off, the first term promotes better performance in online signal reconstruction, while the second term promotes better performance in offline signal reconstruction. The hyperparameters can be selected according to the application's priorities or via grid search. Given that each cluster may have a different number of non-fixed sensors, $s_k = \mathcal{C}_k \setminus \mathcal{R}_{c_k}$, a global value for the hyperparameters ($\varrho$ and $\phi$) might not engage the different terms. Hence, a normalization strategy per cluster is used to modulate their values:
\begin{align}
    \varrho & = \bar{\varrho}\cdot \frac{\Delta A}{\Delta B}  = \bar{\varrho}\cdot\frac{T\cdot(\max(\boldsymbol{\psi}) -\min(\boldsymbol{\psi}))}{T-1} \\
    \phi & = \bar{\phi}\cdot \frac{\Delta A}{\Delta C}  = \bar{\phi}\cdot\frac{T\cdot(\max(\boldsymbol{\psi}) -\min(\boldsymbol{\psi}))}{\max(\mathbf{p}_{s_k})-(\mathbf{p}_{s_k}^\top\mathbf{1} - T)/|s_k|} \nonumber
\end{align}
where $\Delta A$, $\Delta B$, and $\Delta C$ approximate the differences in objective value between the worst and best schedule according to the three different terms.

\subsubsection{Accommodating multiple criteria}
Depending on the application and use case, it may be relevant to include additional criteria influencing sensor selection. For instance, in a heterogeneous network comprising sensors of varying accuracy, such as low- and mid-cost sensors, it could be useful to select sensors with higher precision regardless of their importance in the graph topology. Furthermore, since the scheduling process involves selecting sensors of varying quality and energy budget, it may be worth prioritizing the optimal selection at certain times of day. For example, the sensors monitoring critical industrial assets could be activated during peak usage hours. In short, the objective function in eq. (\ref{eq:scheduler}) and eq. (\ref{eq:scheduler_gap}) can be extended to a multi-objective function:
\begin{align}
    \min_{\{\mathbf{h}^{(k)}_t\}_1^{T}} & \hspace{10pt}  -\sum_{t=1}^{T} \left ( 1 + \lambda\cdot\xi_t \right)  \left ( \boldsymbol{\psi}^\top + \gamma \cdot\boldsymbol{\theta}_{\mathcal{C}_k}^\top \right) \mathbf{h}^{(k)}_t 
\end{align}
where $\boldsymbol{\theta}_{\mathcal{C}_k}{\in}\mathbb{R}^{|\mathcal{C}_k|}$ is a weighting vector depending on the sensor precision, $\boldsymbol{\xi}{\in}\mathbb{R}^T$ are the priorities for all sampling instants.

\subsubsection{Graph signal reconstruction}
Once the activation matrix $\mathbf{H}$ is obtained, the last step is to solve the inverse problem in eq. (\ref{eq:obs}) to obtain the full graph signal $\mathbf{x}_t{\in}\mathbb{R}^n$. Classic approaches rely on the graph Tikhonov regularization employing different prior terms such as the graph smoothness (\(\mathbf{x}_t^\top\mathbf{L}\mathbf{x}_t\)) or the graph total variation ($\|\mathbf{L}\mathbf{x}_t\|_1$). In this paper, we propose the use of different graph signal reconstruction techniques to estimate the graph signal $\mathbf{x}$ from the sensed measurements $\mathbf{y}$:
\begin{equation}
    \hat{\mathbf{x}}_t = f(\mathbf{y}_t, \mathbf{C}_t, \mathbf{W})
\end{equation}
where $\mathbf{L}{\in}\mathbb{R}^{n \times n}$ is the Laplacian matrix, which can be obtained as $\mathbf{L}{=}\mathbf{D}-\mathbf{W}$ and $\mathbf{D}=\operatorname{diag}(\mathbf{W}\mathbf{1}_n)$, where $\mathbf{1}_n$ is the ones column vector.  We identify two possible signal reconstruction modes, \textit{online} and \textit{offline}. The \textit{online} mode requires the signal reconstruction to be performed at each sensor sampling step, which is required for real-time applications. The challenge of this approach is that each hour of the day has its own sampling mask $\mathbf{C}_t$, and the full set of observations during the training $t_r$ are limited, hindering the training of deep models. At this point, graph Tikhonov regularization can be employed to estimate the unobserved components while promoting graph signal smoothness:
\begin{equation}
    \min_{\hat{\mathbf{x}}_t} \| \mathbf{C}_t\hat{\mathbf{x}}_t - \mathbf{y}_t \|_2^2 + \tau \cdot \hat{\mathbf{x}}_t^\top \mathbf{L}\hat{\mathbf{x}}_t
\end{equation}

\begin{table*}[t]
\centering
\caption{Datasets used for evaluation purposes.}
\label{tab:datasets}
\begin{tabular}{@{}llllllll@{}}
\toprule
Case Study   & Parameter  & Location   & \# sensors & Sampling & \# samples & \# days & Time span \\ \midrule
\textit{D.1} & O$_3$ &  Barcelona  & 9          & 1h    & 9384  & 391              & 2023-2024      \\
\textit{D.2} & Temp. & Catalonia & 71         & 1h    & 8568  & 357              & 2016      \\
\bottomrule
\end{tabular}
\end{table*}

The \textit{offline} mode takes the measurements obtained in a day and the corresponding non-observed components $\mathbf{X}{\in}\mathbb{R}^{T\times n}$ and performs time-varying signal reconstruction via matrix completion to obtain more accurate estimates, which is useful for applications not requiring real-time estimates. Hence, we propose the use of the Sobolev smoothness-based matrix completion method \cite{giraldo2022reconstruction} to reconstruct the unobserved samples during a day. Given the activation matrix $\mathbf{H}$ obtained by the optimization problem in eq. (\ref{eq:scheduler}), the Sobolev smoothness reconstruction is defined as \cite{giraldo2022reconstruction}:
\begin{equation}\label{eq:sob}
    \min_{\hat{\mathbf{X}}} \frac{1}{2}\|\mathbf{H}\odot\hat{\mathbf{X}} - \mathbf{Y}\|_F^2 + \frac{\nu}{2} tr\left ( (\hat{\mathbf{X}}^\top\mathbf{D}_h)^\top (\mathbf{L}+\epsilon\mathbf{I})^{\kappa}(\hat{\mathbf{X}}^\top\mathbf{D}_h)\right)
\end{equation}
where $\mathbf{D}_h{\in}\mathbb{R}^{T\times T-1}$ is the temporal difference operator, $\mathbf{Y}{=}[(\mathbf{C}_1^\top\mathbf{y}_1), \dots , (\mathbf{C}_T^\top\mathbf{y}_T) ]^\top {\in}\mathbb{R}^{T\times n}$ is the matrix of observations with zero-filled gaps. $\nu$ controls the regularization term, and $\kappa$ and $\epsilon$ control the Sobolev smoothness term. In fact, GASSv2 has been designed to promote unique solutions to eq. (\ref{eq:sob}). For the solution to be unique, two sufficient (but not necessary) conditions must be met: that all nodes are sampled at least once, and that there must exist a time $t_0$ such that, for all other times $t_i$, there is a node activated at both times (see Theorem 1 \cite{qiu2017time}).

\subsubsection{Algorithm}
Algorithm \ref{alg:proposed} summarizes the different steps for the correct application of the proposed framework. From graph learning, to solving the scheduler problem in eq. (\ref{eq:scheduler}), or eq. (\ref{eq:scheduler_gap}), cluster-wise and performing online and offline graph signal reconstruction at deployment. After solving the sensor scheduling problem (line 10) the hyperparameters for the graph signal reconstruction models are found to minimize the reconstruction error in a validation set. The hyperparameters of the weighting terms of GASSv2 optimization function can also be included at the hyperparameter selection stage. Then, at the deployment phase, the signal is reconstructed online as each sensor is activated, and finally, at the end of the day or after a batch of collected measurements, the offline reconstruction is done via matrix completion.

\begin{algorithm}[!h]
\small
\caption{GASS/v2 Sensor Scheduling framework.}
\label{alg:proposed}
\begin{algorithmic}[1]
    \item[] \vspace{5pt} \textit{\#\#\# Scheduling Phase \#\#\#} \vspace{5pt}
     \INPUT $\{\mathbf{X}^{tr}, m, \alpha, \beta\ , \mathbf{p}, \mathcal{R}, \boldsymbol{\rho}, \boldsymbol{\xi}, \gamma, \lambda, \bar{\varrho}, \bar{\phi}\}$ \hfill \Comment{Training data and hyperparameters}

    \State $\mathbf{X}^{val}$ $\gets$ $\text{ValidationSplit}(\mathbf{X}^{tr})$
    \State $\tilde{\mathbf{X}}^{tr}, \tilde{\mathbf{X}}^{val}, \boldsymbol{\mu}^{tr}, \boldsymbol{\sigma}^{tr}$ $\gets$ $\text{Standardization}(\mathbf{X}^{tr}, \mathbf{X}^{val})$ 
    
    \State $\mathbf{W}$ $\gets$ $\text{GraphLearning}(\tilde{\mathbf{X}}^{t_r}, \alpha, \beta)$ \hfill \Comment{Graph Learning}

    \State $\{\mathcal{C}_1,\dots,\mathcal{C}_m\}$ $\gets$ $\text{Clustering}(\mathbf{X}^{t_r}, m)$

    \State $\mathbf{W}^*$ $\gets$ $\mathbf{C}_{\mathcal{R}^c}\mathbf{W}\mathbf{C}_{\mathcal{R}^c}^\top$ \hfill \Comment{Subgraph}

    \State $\boldsymbol{\psi}$ $\gets$ $\text{TopoScores}(\mathbf{W}^*)$ \hfill \Comment{Compute topological scores}

    \State $\mathbf{H}$ $\gets$ $\{\}$ \hfill \Comment{Activation matrix}
    \For {$k=1, \dots, m$} \hfill \Comment{Solve Eq. (6) or Eq.(7)}

    \State $\mathbf{H}^{(k)}$ $\gets$ $\text{SolveSched}(\boldsymbol{\psi}_{c_k}, \mathcal{R}_{c_k}, \mathbf{p}_{c_k}, \boldsymbol{\theta}_{c_k}, \boldsymbol{\xi}, \gamma,\lambda, \bar{\varrho}, \bar{\phi})$ 

    \State $\mathbf{H}$ $\gets$ $\mathbf{H}\bigcup\{\mathbf{H}^{(k)}\}$

    \EndFor

    \State $\hat{\tau},\hat{\nu}, \hat{\epsilon}, \hat{\kappa}$ $\gets$ $\text{HyperparameterSelection}(\tilde{\mathbf{X}}^{val})$
    \item[] \vspace{5pt} \textit{\#\#\# Signal Reconstruction Phase \#\#\#} \vspace{5pt}
    \INPUT $\{\mathbf{y}_t, \hat{\tau},\hat{\nu}, \hat{\epsilon}, \hat{\kappa}, \mathbf{H}\}$ \hfill \Comment{Observed signal}
    \State $\mathbf{C}_t$ $\gets$  $\mathbf{h}_t$ \hfill \Comment{Get activation mask}
    \State $\hat{\mathbf{x}}_t$ $\gets$ $f_{tik}(\mathbf{y}_t, \mathbf{C}_t, \mathbf{W}, \hat{\tau})$ \hfill \Comment{Online reconstruction}

    \State $\mathbf{Y}$ $\gets$ $\mathbf{Y} \cup \{\mathbf{C}_t^\top\mathbf{y}_t\}$

    \If{$\mathbf{Y}$ \text{complete}} \hfill \Comment{Daily observations assembled ?}
        \State $\hat{\mathbf{X}}$ $\gets$ $f_{sob}(\mathbf{Y}, \mathbf{H}, \mathbf{W}, \hat{\nu}, \hat{\epsilon}, \hat{\kappa})$  \Comment{Offline reconstruction}
        \State $\mathbf{Y}$ $\gets$ $\emptyset$
        \State \Return $\hat{\mathbf{X}}$
    \EndIf

    \State \Return $\hat{\mathbf{x}}_t$
\end{algorithmic}
\end{algorithm}

\section{Case Studies}
\label{sec:data}
We selected two environmental monitoring case studies that differ in deployed sensor network size, spatial coverage, and measured variable. Both provide hourly measurements, so we use the same sampling interval in the two evaluations. 

Case study \textit{D.1} consists of hourly tropospheric ozone (O$_3$) measurements collected in 2023 and 2024 by nine high-precision sensors deployed by the Spanish government in the Barcelona metropolitan area \footnote{The air quality data can be downloaded at \href{https://mediambient.gencat.cat/es/05_ambits_dactuacio/atmosfera/qualitat_de_laire/vols-saber-que-respires/descarrega-de-dades/descarrega-dades-automatiques/index.html}{gencat website}.}. This network uses high-precision instruments to comply with European Directive 2024/2881 on air quality data and has no power constraints, so its sensors can be regarded as always-on. In a heterogeneous deployment, they would act as the backbone to which energy-constrained IoT nodes are added to increase the monitoring coverage. The small network makes it feasible to enumerate all sensor subsets of a given size and use the best-performing subset as a reference when comparing sensor selection methods. 
 
Case study \textit{D.2} consists of hourly ambient temperature measurements collected in 2016 by 71 XEMA monitoring network sensors across 31,895 km$^2$ in Catalonia, Spain, deployed by the Catalan meteorological service \footnote{The data for the XEMA temperature monitoring network can be downloaded at \href{https://www.meteo.cat/observacions/xema}{meteocat website}.}. The network has a higher monitoring density in major cities and provincial capitals. This dataset allows us to assess reconstruction accuracy and scheduling cost on a larger network with uneven sensor coverage. Table \ref{tab:datasets} summarizes the two datasets. Since both networks are governed and maintained by public institutions, none of their sensors has energy constraints. For the evaluation, we therefore simulate heterogeneous scenarios on top of the real data by assigning energy budgets to some sensors and treating others as always-on.

\begin{figure*}[t]
    \centering
    \includegraphics[width=0.97\textwidth]{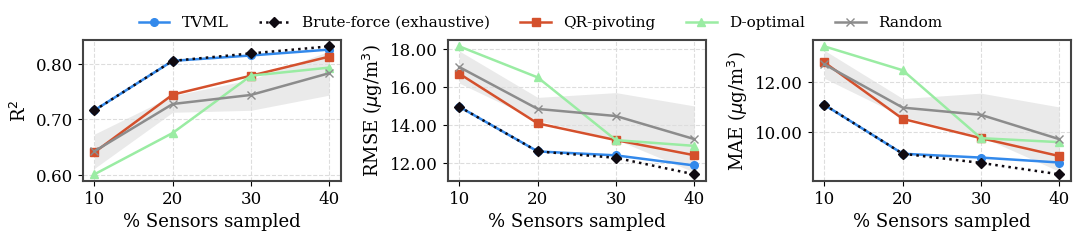}
    \caption{Test signal reconstruction performance for the online method (Tikhonov regularization) and dataset \textit{D.1}.}
    \label{fig:sensor_selection_comp}
\end{figure*}

\section{Experimental Results}
\label{sec:results}
We test how well the proposed sensor scheduling model (GASS) reconstructs unobserved measurements when only a fraction of sensors can be active at each sampling time. We first assess the choice of TVML \cite{niresi2026time} as the sensor selection method in GASS. Exhaustive search provides a reference by evaluating all subsets of a given size on the nine-sensor network. QR-based selection \cite{manohar2018data} provides a low-rank baseline that selects sensors to recover the dominant modes in the data, and convex D-optimal selection \cite{joshi2008sensor, paredes2024convex} provides a baseline grounded in optimal experimental design. The aim of this comparison is to determine which model best suits the scheduler's sensor selection criterion. TVML is a criterion designed for graph-based applications, while the others are criteria that are currently used in schedulers.

We then compare GASS with random scheduling and D-optimal scheduling  \cite{rusu2017sensor,bushnaq2020sensor} at different sampling rates and with different proportions of always-on sensors. Random scheduling provides a reference for feasible schedules that assign no preference to individual sensors. D-optimal scheduling provides an optimization-based comparison that allocates activations under energy constraints using an information-based criterion.

\textbf{Evaluation settings:} 25\% of the data is used for training, while 75\% of the data is used for testing the signal reconstruction performance. This split was designed to simulate real-world applications where the training or warm-up period is as short as possible. This is because it requires all the sensors in the network to take measurements in order to learn the scheduling. From the training data, a 10\% is used for validation to select the best set of hyperparameters for the graph signal reconstruction models. For the graph learning model, we have set the hyperparameters to $\alpha{=}0.5$ and $\beta{=}1.0$ for \textit{D.1} and $\alpha{=}0.5$ and $\beta{=}5.0$ for \textit{D.2} to promote sparse graphs (density around 0.5). When the application provides a known topology, GASS can also use a predefined graph, such as one based on the physical connections between sensor locations in a water distribution network. Both datasets provide hourly measurements, therefore, we set the number of sampling steps to $T{=}24$. To ensure a fair comparison, D-optimal selection is carried out using the regularized information matrix for the graph Tikhonov regularization, M=$\operatorname{diag}(\mathbf{h})\sigma^{-2} + \mathbf{L}$, resulting in an objective function $-\text{logdet}(\text{M})$. Moreover, a randomized thresholding procedure is used as in \cite{bushnaq2020sensor} and the different approaches are compared against an energy-aware random schedule. 
Different performance metrics are computed for the non-activated sensors, the R$^2$, the root mean square error (RMSE), and the mean absolute error (MAE). The implementation for the GASS model has been done in Python 3.14 and CVXPY library version 1.8\footnote{Implementation and evaluation code can be found at XXXX}.

\subsection{Sensor selection baseline}
When only a few sensors can be active, the choice of which sensors to sample can have a substantial effect on reconstruction accuracy. We use the nine-sensor ozone network (\textit{D.1}) to test how closely TVML and the other selection methods approach an exhaustive-search reference for online reconstruction. For each subset size \(q\), exhaustive search evaluates all \(\binom{n}{q}\) subsets and retains the one with the lowest validation error. We also include uniform random selection over five trials. We use the validation set to tune the hyperparameters of each selection method and the graph Tikhonov regularization \(\tau\). 

Figure \ref{fig:sensor_selection_comp} shows the testing metrics under the online graph signal reconstruction model and the different sensor selection models. As it can be seen, the brute-force approach produces the best results for all sampling percentages since it selects the subset of sensors with the lowest validation error. Nevertheless, the TVML achieves near-optimal performance for low sampling percentages ($<$30\%). In fact, with 20\% of sampled nodes, the TVML achieves a signal reconstruction performance of 0.80 R$^2$. At the high sampling regime, the difference between the different methods diminishes. It is worth noting that the random selection does not produce poor results. In fact, the basis spanned by the graph Fourier transform of the Laplacian matrix $\mathbf{L}$ is almost a low-coherent subspace ($\mu=1.48$ for the dominant 3 lowest frequencies), meaning random sampling can lead to decent results \cite{puy2018random}. TVML’s performance at low sampling fractions supports its use as the sensor selection criterion in GASS. The following section evaluates how this criterion performs when activations are scheduled over time under individual energy budgets.

\begin{figure*}[h]
    \centering
    \begin{subfigure}[b]{0.32\textwidth}
        \centering
        \includegraphics[width=\textwidth]{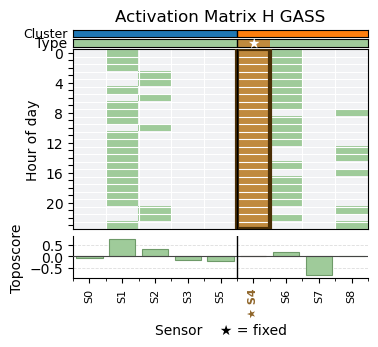}
        \caption{GASS result for the original formulation with one fixed sensor.}
        \label{fig:example_1}
    \end{subfigure}
    \hfill 
    \begin{subfigure}[b]{0.32\textwidth}
        \centering
        \includegraphics[width=\textwidth]{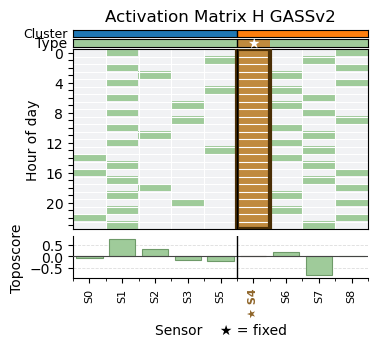}
        \caption{GASSv2 result for the gap-promoting formulation.}
        \label{fig:example_2}
    \end{subfigure}
    \hfill
    \begin{subfigure}[b]{0.32\textwidth}
        \centering
        \includegraphics[width=\textwidth]{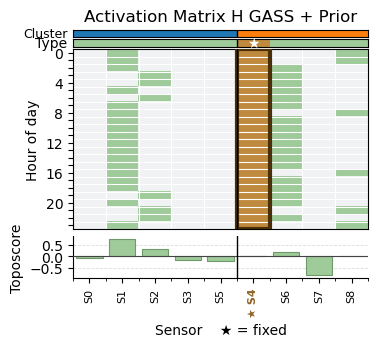}
        \caption{GASS result for the hour-promoting reconstruction prior (from 10 am to 3 pm).}
        \label{fig:example_3}
    \end{subfigure}
    \caption{Example of the GASS scheduling applied to dataset \textit{D.1} when there is one fixed sensor and two more sensors are selected.}
    \label{fig:sched_example}
\end{figure*}

\subsection{Sensor scheduling evaluation}
This section evaluates the effectiveness of the proposed GASS model for online and offline graph signal reconstruction. To this end, various node sampling percentages ($m$ selected sensors) have been evaluated, and a certain percentage of unconstrained fixed sensors has been simulated ($|\mathcal{R}|$). Five repetitions were carried out for each sampling configuration, and the average performance and 95\% confidence interval were reported. A uniform power budget $\mathbf{p}$ for the constrained non-fixed sensors has been simulated, allowing 16 activations per day per sensor ($p_i=16$).

To better understand how GASS works, we present the sensor scheduling learned for a specific case. Figure \ref{fig:sched_example} shows the activation matrix $\mathbf{H}$ obtained by GASS and GASSv2 (with hyperparameters $\bar{\varrho}{=}0.3$ and $\bar{\phi}{=}0.5$) on dataset \textit{D.1}, selecting two sensors out of nine ($m$=2) and with one fixed sensor ($|\mathcal{R}|=1$). Firstly, in the case of GASS, Figure \ref{fig:example_1}, it can be seen that more hours are allocated to the sensors with the highest topological score $\psi_i$, but the solver gives no preference to specific times. Furthermore, it can be seen that at any given time $t$, only two sensors are active apart from the fixed sensor. In the case of GASSv2, Figure \ref{fig:example_2}, continuous sensor activation is penalized, and activation balancing is promoted. In this case, all sensors are activated at least once, which aids offline signal reconstruction.

\begin{figure}[t]
    \centering
    \includegraphics[width=1\columnwidth]{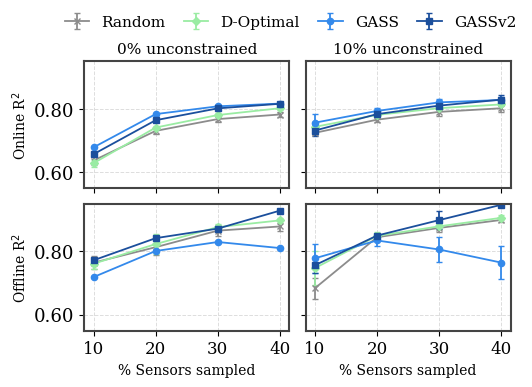}
    \caption{Average online and offline testing signal reconstruction performance and 95\% confidence interval for dataset \textit{D.1} with 0\% and 10\% of unconstrained sensors (one sensor). }
    \label{fig:perf_D1}
\end{figure}
\begin{figure}[t]
    \centering
    \includegraphics[width=1\columnwidth]{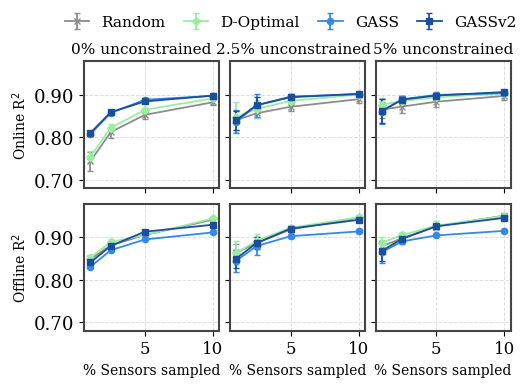}
    \caption{Average testing signal reconstruction performance and 95\% confidence interval for dataset \textit{D.2} with 0\%, 2.5\%, and 5\% of unconstrained sensors.}
    \label{fig:perf_D2}
\end{figure}

Figure \ref{fig:perf_D1} shows the testing signal reconstruction R$^2$ for dataset \textit{D.1} and varying sampling percentages. As can be seen, the GASS scheduler achieves the best online signal reconstruction performance across different sensor sampling rates and percentages of unconstrained sensors. Nevertheless, GASS performs particularly well in low sampling regimes ($<$30\%) where it achieves an R$^2$ of 0.68 for 10\% sampling rate ($m=1$) compared to 0.64 for the energy-aware random and D-optimal methods. As both the sampling rate and the percentage of unconstrained nodes increase, the performance gap between the models diminishes. In the offline case, however, GASS is unable to match the performance of the randomized approaches (random and D-optimal). Thus, GASS does not provide effective scheduling for offline signal reconstruction. In contrast, GASSv2 ($\bar{\varrho}=0.3$ and $\bar{\phi}=0.5$) provides good offline signal reconstruction performance, as the balancing and continuous activation penalization terms promote matrix completion scenarios. GASSv2 shows the greatest improvement at high sampling rates, achieving an R$^2$ of 0.95 compared to 0.90 for the random method and 0.91 for the D-optimal method. Therefore, the GASSv2 offers an optimal balance between online and offline scenarios, outperforming the D-optimal and random schedulers. The other baselines (the D-optimal and random schedulers) deliver good offline performance, since random masks are favourable for matrix completion scenarios. D-optimal uses a randomized rounding procedure for hard thresholding that is suitable for offline reconstruction. 

For the smoother temperature signals in dataset \textit{D.2}, reconstruction \(R^2\) ranges from 0.74 to 0.95 at sampling fractions between approximately 1\% (\(m=1\)) and 10\% (\(m=7\)), Fig. \ref{fig:perf_D2}. GASS achieves the highest online reconstruction accuracy at low sampling fractions, with improvements of 10\% over D-optimal and random scheduling. GASSv2 follows closely and also improves on the baselines at sampling fractions below$<$10\%. For offline reconstruction, GASSv2 achieves accuracy comparable to that of the random schedulers. 

These results support using GASS when online reconstruction is the primary objective. GASSv2 is a suitable choice when the same schedule must support both online and offline reconstruction.

\subsection{Multi-objective scheduling}
\label{subsec:multi}
The GASS objective can account for differences in sensor precision and give greater weight to sampling times when accurate reconstruction is particularly important, Section \ref{sec:methods}. We illustrate the effect of time-dependent priorities by assigning a higher weight to the hours from 10 a.m. to 3 p.m. (\(\boldsymbol{\xi}_{\mathrm{mid}}=5\) and \(\lambda=1\)). With equal weights across the day, GASS allocates more activations to sensors with higher topological scores, and their timing is left to the solver (Fig. \ref{fig:example_1}). With higher weights from 10 a.m. to 3 p.m., the schedule shifts activations of these sensors into the priority window while respecting the same daily energy budgets (Fig. \ref{fig:example_3}).

\subsection{Computational complexity}
\label{subsec:complexity}
\begin{figure}[!h]
    \centering
    \includegraphics[width=0.8\columnwidth]{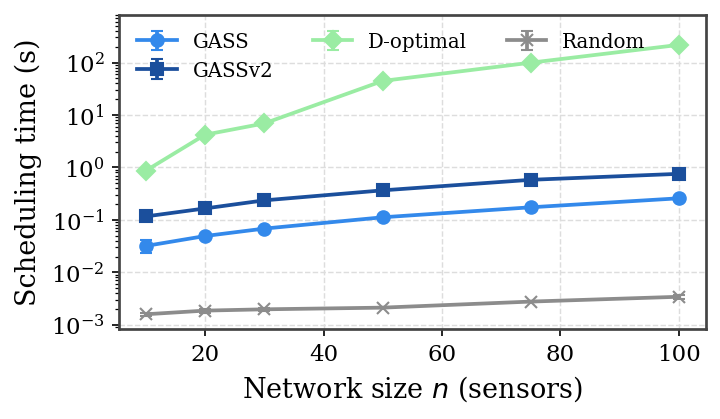}
    \caption{Average solving time over a synthetic dataset of increasing network size $n$.}
    \label{fig:sched_time}
\end{figure}

This section evaluates the computational complexity and scalability of the proposed model in comparison with its optimality-based counterpart. To this end, we have used a synthetic dataset of increasing size in which samples have been simulated using a linear Gaussian factor model defined as:
\begin{equation}
    \mathbf{x} = \mathbf{P}\mathbf{z} + \boldsymbol{\epsilon}
\end{equation}
where $\mathbf{x}{\in}\mathbb{R}^n$, $\mathbf{P}{\in}\mathbb{R}^{n\times f}$ is the loading matrix, $\mathbf{z}{\in}\mathbb{R}^f$ are the latent factors distributed as $z{\sim}\mathcal{N}(0, \mathbf{I}_f)$, where $f=n/2$, and $\boldsymbol{\epsilon}$ is Gaussian noise, $\epsilon{\sim}\mathcal{N}(0, \mathbf{I}_n)$. 
Figure \ref{fig:sched_time} shows the average scheduling time for increasing network size $n$ and five repetitions on an Intel Core i7-1355U computer with 16GB of RAM, Python 3.14, and CVXPY optimization library. As can be seen, while the scheduling time for small-scale networks ($<$20 nodes) remains bounded around a few seconds, the optimality-based scheduler time increases significantly as the network size increases, becoming expensive. In contrast, the GASS scheduling time remains limited as the sensor network size increases. This is due to the cluster-wise nature of the model, where, on average, we encounter clusters that are considerably smaller than the original network. Finally, it is worth noting that the scheduling time could be optimized further by making use of the model's cluster-wise nature and parallelizing the scheduling on a cluster-wise basis.

\subsection{Limitations}
\label{subsec:limitations}

Solving the scheduling problem separately for each cluster reduces the size of the optimization problems, but makes feasibility depend on how the sensors are grouped. Equation~\eqref{eq:scheduler} requires one energy-constrained sensor per cluster to be active at every sampling step, even when the cluster already contains a fixed sensor. The energy-constrained sensors in each cluster must therefore have enough combined activation capacity to cover all \(T\) sampling steps:
\begin{equation}
    \sum_{i\in \mathcal{C}_{k}\setminus\mathcal{R}_{c_k}}  p_{i} \ge T, \hspace{10pt}  k=1,\dots, m 
\end{equation}
Under the constraints in Eq.~\eqref{eq:scheduler}, this condition is also sufficient for feasibility. For example, a cluster with only one energy-constrained sensor is feasible only if that sensor can be active at all \(T\) sampling steps. A cluster containing only fixed sensors is infeasible under the current formulation. As a result, a network can have enough activation capacity in aggregate and still yield an infeasible schedule if that capacity is unevenly distributed across clusters.

The feasibility condition can be checked immediately after clustering, before solving the scheduling problems. If a partition fails this check, one option is to rerun clustering with different initializations and retain only feasible partitions. Another is to reduce \(m\) and recluster, which lowers the number of energy-constrained sensors sampled at each step. Constrained clustering can enforce a minimum cluster size \cite{bradley2000constrained}. A minimum cluster size can reduce the occurrence of small clusters. Enforcing the required total activation budget of the energy-constrained sensors in each cluster would guarantee scheduling feasibility directly.

\section{Conclusion}
\label{sec:conclusion}
This work proposes a graph-aware sensor scheduling (GASS) framework that accounts for relationships between sensors modeled as graphs. GASS uses the same learned graph to guide sensor scheduling and reconstruct unobserved measurements. It uses graph centrality to score sensors and solves an integer linear program for each cluster to allocate activations under sensor-specific energy budgets. The formulation accommodates always-on sensors, differences in measurement precision, and priorities that vary throughout the day. GASSv2 extends this formulation by encouraging broader coverage across sensors and penalizing consecutive activations of the same sensor, producing measurements that are better distributed for offline matrix completion. 

Experiments on ozone and temperature monitoring networks show that GASS’s clearest advantage over random and D-optimal scheduling is in online reconstruction when few sensors are active. GASSv2 retains much of that advantage while remaining competitive with random scheduling for offline reconstruction. The results support using GASS when online accuracy is the primary objective and GASSv2 when the same schedule must support both online and offline estimates. 

Future work will focus on using inductive graph signal reconstruction techniques based on graph neural networks and transfer learning in environments with limited data. Additionally, dedicated clustering techniques will be studied to avoid infeasibility whilst maintaining good sensor separation.

\section*{Acknowledgment}
Pau Ferrer-Cid’s contributions to this work were supported by Grant PID2025-173773OB-I00 funded by MCIN/AEI/ 10.13039/501100011033 and by “ERDF A way of making Europe”. The contributions of Keivan Faghih Niresi and Olga Fink were supported by the Swiss Federal Institute of Metrology (METAS).

\ifCLASSOPTIONcaptionsoff
  \newpage
\fi



%
\bibliographystyle{IEEEtran}
\bibliography{bibliography}

%




\end{document}